\documentclass[letterpaper, 10 pt, conference]{ieeeconf}  

\IEEEoverridecommandlockouts                              

\usepackage{amsmath}
\usepackage{amssymb}  
\usepackage[final]{graphicx}
\usepackage{bm}
\usepackage{cite}
\usepackage[tracking]{microtype}
\usepackage[shortcuts, acronym, toc, nonumberlist=false]{glossaries}
\newacronym{marl}  {MARL}   {Multi-Agent Reinforcement Learning}
\newacronym{pomg}  {POMG}   {Partially Observable Markov Game}
\newacronym{ne}    {NE}     {Nash Equilibrium}
\newacronym{rl}    {RL}     {Reinforcement Learning}
\newacronym{sac}   {SAC}    {Soft Actor Critic}

\newcommand{\etal}{et al.\ }
\newcommand{\ie}{i.\,e.,\ }
\newcommand{\eg}{e.\,g.,\ }

\usepackage{booktabs}
\usepackage{boldline}
\usepackage{siunitx}
\newcommand{\tabref}[1]{Table~\ref{tab:#1}}

\title{\LARGE \bf
Parameter Sharing Reinforcement Learning for Modeling Multi-Agent Driving Behavior in Roundabout Scenarios
}

\author{Fabian Konstantinidis$^{1}$,
        Moritz Sackmann$^{2}$,
        Oliver De Candido$^{3}$,
        Ulrich Hofmann$^{1}$,\\
        J\"orn Thielecke$^{2}$ and
        Wolfgang Utschick$^{3}$
\thanks{This work is a result of the research project @CITY -- Automated Cars and Intelligent Traffic in the City. The project is supported by the Federal Ministry for Economic Affairs and Energy (BMWi), based on a decision taken by the German Bundestag. The author is solely responsible for the content of this publication.}
\thanks{$^{1}$Pre-Development of Automated Driving, AUDI AG, 85045 Ingolstadt, Germany. Email: 
        {\tt\small \{fabian.konstantinidis, ulrich.hofmann\}@audi.de}}%
\thanks{$^{2}$Institute of Information Technology, FAU Erlangen-N\"urnberg, 91058 Erlangen, Germany.  Email: 
        {\tt\small moritz.sackmann@fau.de}}%
\thanks{$^{3}$Department of Electrical and Computer Engineering, Technical University of Munich, 80333 Munich, Germany.  
Email: {\tt\small oliver.de-candido@tum.de}
}%
}

\begin{document}

\maketitle
\thispagestyle{empty}
\pagestyle{empty}

\begin{abstract}

Modeling other drivers' behavior in highly interactive traffic situations, such as roundabouts, is a challenging task. We address this task using a \gls{marl} approach that learns a driving policy based on a minimal set of assumptions: drivers want to move forward and avoid collisions while maintaining low accelerations. Each agent's actions depend only on his observation of the local environment; no explicit communication between agents is possible. In order to teach the agents to safely interact with each other, and for example, respect right-of-way rules, we use parameter sharing: During training all vehicles are controlled by the same policy and the aggregated experiences are used to improve the policy. Moreover, parameter sharing enables us to use the efficient \gls{sac} algorithm for training. The approach is evaluated in a roundabout setting with different traffic densities. Furthermore, the ability of the model to generalize is assessed in an untrained roundabout. In both settings, success rates above 97\% demonstrate that a safe and transferable policy is learned.
\end{abstract}

\glsresetall


\section{INTRODUCTION AND RELATED WORK}

Realistic models of other drivers' behavior are a key component in the development of automated vehicles. The most prominent applications are the prediction of other vehicles' reactions to one's own behavior in interactive motion planning, such as  \cite{Hubmann18}, and the simulation of other vehicles for closed-loop validation of driving functions, \eg \cite{Carla17}.

Behavior models can be directly specified, for example \cite{Schulz18, Treiber00}. However, in order to obtain a realistic model, this entails manually specifying many human driver characteristics, for example: How do drivers typically approach a roundabout? At which distance do they decide whether to enter or stop at the yield line? How do they accelerate or brake in curves?

In this work, we explore a different approach: Instead of directly specifying a driver model, we specify a simple reward function that describes desirable behavior, \eg the vehicle should move forward, avoid collisions, stay within the road markings, and keep longitudinal and lateral accelerations low. This is a more succinct definition of the driving task than directly specifying the policy. We use \gls{marl} \cite{Zhang19} to automatically derive a policy that maximizes this reward function. 

The main idea of \gls{rl} is to aggregate experiences, \ie which states and actions lead to high or low rewards, by performing different actions in a simulation environment. Based on these experiences, a policy neural network is trained to select appropriate actions that maximize the reward.

\begin{figure}
      \centering
      \includegraphics[scale=0.5]{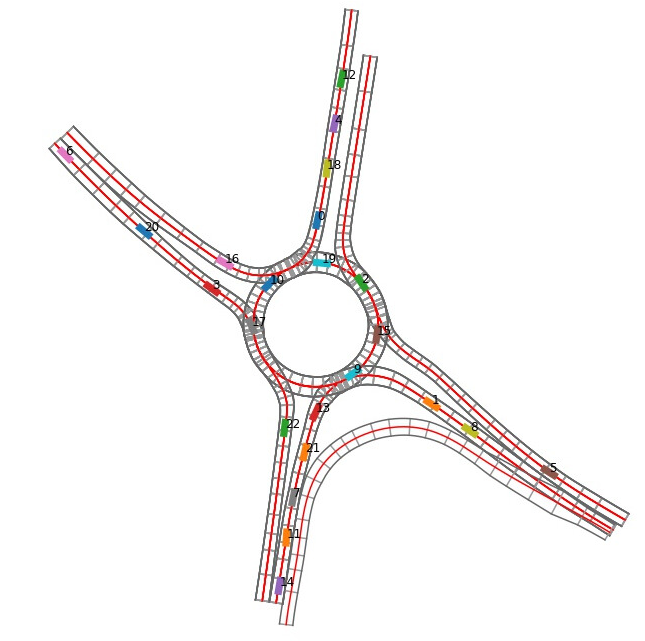}
      \caption{A birds-eye view of the training roundabout in our simulation. The goal of this work is to learn a policy to safely navigate through the roundabout at high traffic densities.}
      \label{fig:traffic_sit}
\end{figure}

In a multi-agent scenario, such as the roundabout in Figure \ref{fig:traffic_sit} we use for our experiments, a new issue arises compared to single-agent \gls{rl}: How should all surrounding agents be modeled? This is a "chicken or egg" challenge: A model of the other agents is required to learn a policy which interacts with them.

To alleviate this issue, other works use an open-source driving simulator such as CARLA \cite{Carla17} or SUMO \cite{Krajzewicz12} to learn policies in urban scenarios, see, \eg  \cite{BoutonSumo17,Li19,Chen19,Chen20}. However, one major drawback of such solutions is that the driver models used for controlling the other traffic participants are limited in their application, as they are not designed for complex interactions that may occur in dense traffic situations. Another approach for modeling the other traffic participants is \emph{self-play} \cite{Silver17}, which comes from the field of game theory. In self-play, the other agents are controlled by previous copies of the trained policy. Tang \cite{Tang20} uses this approach to train a driver model to maneuver through a multi-lane scenario in dense traffic. In \cite{Bouton20}, a driver model is trained to merge onto another lane to overtake a standing vehicle. Both \cite{Tang20} and \cite{Bouton20} initially model the other traffic participants with the Intelligent Driver Model\cite{Treiber00}, and later replace them with copies of the trained policies in a multi-level procedure. In each level, more vehicles are replaced with the learned model. Still, these approaches require an existing driver model to bootstrap the other traffic participants. 

In contrast, we assume that all agents are controlled by a copy of the same shared policy trained using the experiences of all agents. This approach is called \emph{parameter sharing} \cite{Tan93,Gupta17}. Learning is centralized in this method, but the execution is decentralized depending on the local observations. By exploiting the homogeneity of the agents, in \cite{Kaushik18} a driver model for lane-keeping and overtaking in highway scenarios is trained.

In this work, we apply \gls{marl} to learn a driver model that is capable of navigating through roundabouts with dense traffic. We apply the concept of parameter sharing to train a shared policy in a centralized training curriculum. However, during execution, each agent uses a copy of the trained policy to map its local observations to actions. To generalize the policies to different traffic densities, we populate the environment with a varying number of vehicles during training. To the best of our knowledge, this is the first work that targets multi-agent learning based on parameter sharing in roundabout scenarios. 

\section{TECHNICAL BACKGROUND}
\subsection{Reinforcement Learning}
\gls{rl} is a subfield of machine learning, where an agent tries to learn a policy $\pi$ that maximizes a numerical reward signal $r$. The agent is able to observe the state $s \in S$ of its environment and to execute different actions $a \in A$ to interact with its environment, where $S$ and $A$ are the sets of possible states and actions, respectively. The challenge is to discover not only which actions yield high rewards immediately, but also how the actions affect the situation in the long-term. 

Two relevant quantities describing the performance of the agent are the \textit{state-value function},
\begin{equation}\label{eq:v-value}
    V(s_t) = \mathbb{E} \left[\sum_{k=0}^\infty \gamma^k r_{t+k+1} \bigg| s_t, \pi \right],
\end{equation}
and the \textit{state-action-value function},
\begin{equation}\label{eq:q-value}
    Q(s_t,a_t) = \mathbb{E} \left[\sum_{k=0}^\infty \gamma^k r_{t+k+1} \bigg| s_t, a_t, \pi \right].
\end{equation}
The state-value function $V(s_t)$ describes the expected sum of discounted rewards, when the agent starts in state $s_t$ and then follows the policy $\pi$. The state-action-value function $Q(s_t,a_t)$ describes the expected sum of discounted rewards, when the agent starts in state $s_t$, executes action $a_t$ and thereafter follows the policy $\pi$. The discount factor $0 \leq \gamma \leq 1$ weighs the present value of future rewards.

\subsection{The Multi-Agent Case: Partially Observable Markov Game}
We assume that each agent can only observe its local environment and that no explicit communication between traffic participants is possible. This multi-agent decision problem can be modeled as a \gls{pomg} \cite{Lowe20}, which is defined by the tuple $(N, S, A, O, \Omega, p, R, y)$ with $N=\{1, \cdots, n\}$ denoting the set of $n>1$ agents. The situation state $s_t \in S$ at time $t$ comprises the states of all individual agents. Each agent $i \in N$ has its own set of actions $A^i$ and observations $O^i$. The agent's observation function $\Omega^i : S \rightarrow O^i$ maps the situation state $s_t \in S$ to the agent's observation $o_t^i \in O^i$. The state transition function $p : S \times A \times S \rightarrow [0, \infty)$ represents the probability density of the next state $s_{t+1} \in S$ given the current state $s_t \in S$ and the joint actions of all agents $a_t \in A$. After transitioning to the new state $s_{t+1}$, each agent receives a numerical reward $r_{t+1}$ defined by the reward function $R^i : S \times A \times S \rightarrow \mathbb{R}$. The solution of the \gls{pomg} is a policy for each agent $\pi_{\theta_i} : O^i \times A^i \rightarrow [0, \infty)$ that maps local observations to an action density. We refer to the learnable parameters of the $i$-th agent's policy as $\theta_i$. In practice, $\pi_{\theta_i}$ is usually a neural network. For tasks with continuous actions, the network often predicts the mean and covariance of a multivariate Gaussian distribution that parameterizes the action density, \eg acceleration and steering angle. In this work, we use parameter sharing meaning that all agents use the same parameter set $\theta_i = \theta$. 

\subsubsection{Nash Equilibrium}
The \gls{ne} \cite{Nash51} is the most common solution concept for a \gls{pomg}. It is characterized by the set of policies $\Pi^\mathrm{NE} = \{\pi^{\mathrm{NE},1}, \cdots, \pi^{\mathrm{NE},n}\}$ that 
maximizes the expected discounted reward $G^i = \sum_t \gamma^t r_{t+1}^i$ for every agent $i \in N$, given the set of policies of the other agents $\Pi^{\mathrm{NE},\bar{\imath}}$
\begin{equation}
    \forall i : \mathbb{E}\left[ G^i \mid \pi^{\mathrm{NE},i}, \Pi^{\mathrm{NE},\bar{\imath}} \right] \geq \mathbb{E}\left[ G^i \mid \pi^i, \Pi^{\mathrm{NE},\bar{\imath}} \right].
\end{equation}
In other words, the policy $\pi^{\mathrm{NE},i} \in \Pi^\mathrm{NE}$ of the $i$-th agent is the best response to the policies of the other agents $\Pi^{\mathrm{NE},\bar{\imath}} = \Pi^\mathrm{NE} \setminus \{\pi^{\mathrm{NE},i}\}$. No agent can improve his policy, when the other agents act according to $\pi^{\mathrm{NE},j} \in \Pi^{\text{NE},\bar{\imath}}$. If a parameter sharing training curriculum is employed, the learned policies typically converge to a \gls{ne} \cite{Zhang19}.

\subsubsection{Parameter Sharing}
When several agents learn concurrently in a shared environment, each agent is faced with a non-stationary environment \cite{Busoniu10}, \ie the environment changes regardless of the agent's actions. As a result, each learning agent needs to account for the joint behavior of all other agents. Without explicit communication among the agents, the learning process suffers from non-convergence in general \cite{Tan93}. However, by increasing the centralization during learning, \ie using a central model that takes into account the experiences of all agents when training a policy, communication can be ensured and the non-stationarity can be reduced. We address this issue through homogeneous agents being trained via parameter sharing \cite{Tan93,Gupta17}. In the parameter sharing approach, a \emph{single} shared policy is learned using the experiences of all agents simultaneously, \ie $\theta_i = \theta$. During execution, apart from the representation of other agents in the observations, there is no communication between the policies.

In this work, a central model trains a single policy based on the experiences collected by all agents. During execution, each agent uses a copy of the trained policy to map its local observations to actions. This approach has two main advantages: First, it can be easily scaled to an arbitrary number of agents because every agent executes a copy of the same policy. Second, it reduces the multi-agent problem to a single-agent problem, as all agents are controlled by the same policy and treat each other as part of the environment \cite{Terry20}.

\subsection{Soft Actor Critic}
The goal of the \gls{sac} method \cite{Haarnoja18} is to directly learn the parameters $\theta$ of a policy $\pi_\theta$ to maximize the expected return. It can be used to learn policies in the single-agent or, in combination with parameter sharing, in the multi-agent setting. \gls{sac} is a model-free off-policy approach based on the entropy-regularized \gls{rl} framework \cite{Haarnoja17}. 

The idea of entropy regularization is not only to maximize the expected return, but also to maximize the policy entropy, \ie choose actions as randomly as possible, during training. This generally leads to policies being more robust to action and observation noise when executed. In this framework, the entropy augmented optimization problem is
\begin{equation} \label{eq:objective-function}
    \max_\theta \mathbb{E}_{\pi_\theta} \left[ \sum_{t=0}^\infty \gamma^t (r_{t+1} + \alpha H ( \pi_\theta ( \cdot \mid s_t))) \right],
\end{equation}
where $H( \pi ( \cdot \mid s_t))$ is the entropy of the policy for a given state $s_t$. Thus, the optimal policy maximizes not only the expected return, but also its expected entropy. The trade-off between the two is controlled by the non-negative parameter $\alpha$.

The original method \cite{Haarnoja18}, learns approximations for both the state-value function \eqref{eq:v-value} and the state-action-value function \eqref{eq:q-value}. Recent advances, \eg \cite{Haarnoja19, SpinningUp2018}, only require learning an approximation for the state-action-value function. Our work builds upon the variant presented in \cite{SpinningUp2018}. 

\gls{sac} uses three neural networks: The first network is the policy network $\pi_\theta$ that predicts the parameters of a multivariate Gaussian distribution over the action space, given the agent's observation vector. The second and third network both learn approximations of the state-action-value function (Q-function). While a single approximation of the Q-function would be sufficient, using two independent approximations reduces the probability of overestimating Q-values, making the training more robust \cite{Fujimoto18}. The parameters $\phi_1$ and $\phi_2$ of the Q-function networks are trained to minimize the expected mean squared Bellman error
\begin{equation}
    \min_{\phi_k} \mathbb{E}_{\pi_\theta} \left[ \left( Q_{\phi_k} (s_t, a_t) - Y \right)^2 \right] \quad \mathrm{for } \quad k \in \lbrace 1,2\rbrace
    \label{eq:bellman}
\end{equation}
that recursively defines the value of each state-action pair as the sum of the immediate reward $r_{t+1}$, the $\gamma$-discounted value of the subsequent state-action pair $Q_{\phi_{k,\mathrm{target}}} ( s_{t+1}, \tilde{a}_{t+1})$ and the entropy regularization term $\log \pi_\theta$:
\begin{align}
    Y = r_{t+1} + \gamma \bigg(& \min_{k=1, 2} Q_{\phi_{k,\mathrm{target}}} ( s_{t+1}, \tilde{a}_{t+1}) \nonumber \\
    & - \alpha \log \pi_\theta (\tilde{a}_{t+1} \mid s_{t+1})\bigg).
\end{align}

The next action $\tilde{a}_{t+1} \sim \pi_\theta (\cdot \mid s_{t+1})$ is drawn from the current policy in state $s_{t+1}$. Since the $Q_{\phi_k}$ function being trained is also used to compute the target value $Y$, training may diverge. In order to stabilize the training process, \gls{sac} uses two delayed target networks \cite{Mnih15}, one for each Q-network parameterized by $\phi_{1,\mathrm{target}}$ and $\phi_{2,\mathrm{target}}$, which slowly follow the current value of the corresponding Q-network according to $\phi_{k,\mathrm{target}} \leftarrow \rho \phi_{k,\mathrm{target}} + (1-\rho) \phi_k$ with $0 \le \rho \le 1$. 

The stochastic policy is optimized by applying gradient ascent to the expected return and its expected entropy 
\begin{equation}
    \max_\theta \mathbb{E}_{\pi_\theta} \left[ \min_{k=1, 2} Q_{\phi_k} (s_t, a_t) - \alpha \log \pi_\theta (a_t \mid s_t) \right].
    \label{eq:train_network}
\end{equation}

\gls{sac} is an off-policy learning algorithm, which means that the policy can be learned not only from experiences collected while executing the current policy, but also from experiences gathered with any other policy. Thus, an experience replay buffer \cite{Lin04} can be used to store the collected experiences $e_{t+1} = (s_t, a_t, r_{t+1}, s_{t+1})$ to train the three \gls{sac} networks. This is beneficial, because it reduces the number of simulation steps that are required during training.

At training time, the following steps are performed repeatedly: 1) The current policy is executed in the environment until it terminates. Experiences are stored in the replay buffer. 2) A mini-batch is sampled from the buffer to train the models ($Q_{\phi_1}, Q_{\phi_2} \text{and } \pi_\theta$). This mini-batch is used to approximate the expectations in (\ref{eq:bellman}) - (\ref{eq:train_network}), and the model parameters are updated using gradient descent / ascent.

\begin{figure*}[!t]
      \centering
      {
      \setlength{\fboxrule}{0pt}%
      \framebox{\includegraphics[width=0.7\textwidth]{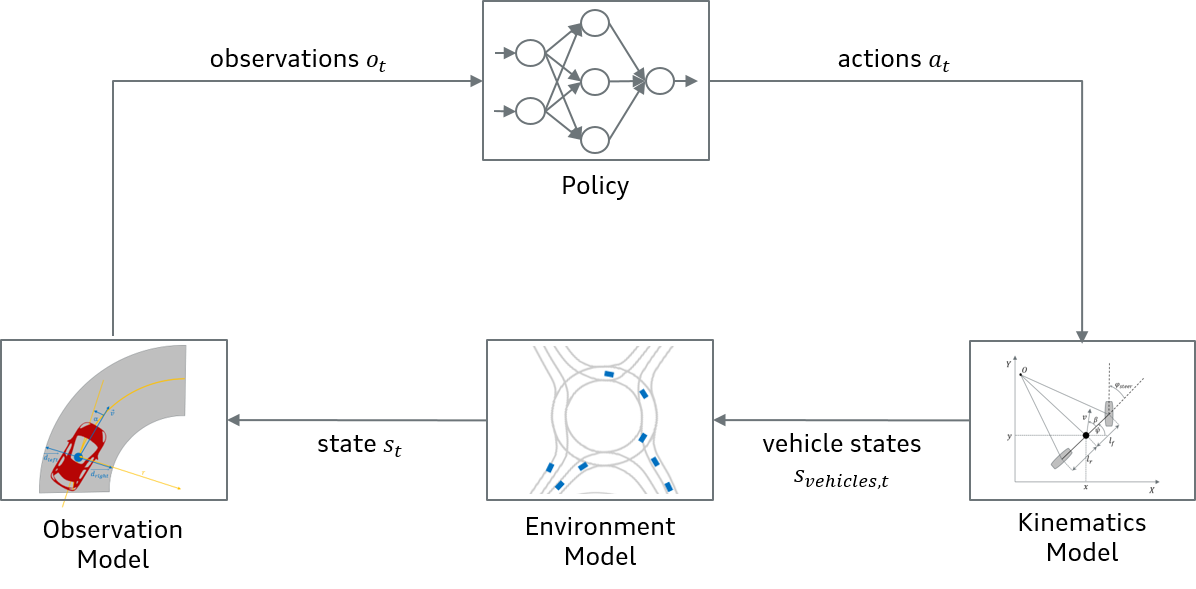}}
      }
      \caption{Simulation framework architecture depicting the action and state space.} 
      \label{fig:system}
\end{figure*}

\section{SYSTEM DESIGN}
The simulation framework consists of four components: an environment model, an observation model, a driver model and a kinematics model. The interplay of these four components is depicted in Figure \ref{fig:system}. 

The environment model contains the current state $s_t$ of the traffic situation including the positions and relations of the $n$ vehicles within the traffic situation. The observation model maps the current state of the environment $s_t$ to a set of observations $o_t=\lbrace o_t^1, \cdots, o_t^n\rbrace$, each describing the traffic situation from one agent's point of view. The driver model represents the policy of the \gls{pomg}, which outputs the actions $a_t^i$ of vehicle $i$ given the local observation $o_t^i$. The state of each vehicle is updated by performing the actions  via the kinematic bicycle model \cite{Kong15}. The new vehicle states of all vehicles are processed by the environment model, which updates the relations among the vehicles resulting in the new state $s_{t+1}$.

\subsection{Frenet Coordinate System}
The Frenet coordinate system \cite{Werling10} is used to model the movement of the vehicles along the road. It is a two-dimensional curvilinear coordinate system along the center line of a road, which forms the reference path. The position of a vehicle is described by the coordinates $u$ and $w$. The coordinate $u$ describes the vehicle position along the reference path and the $w$ coordinate the orthogonal distance to the reference path.

Each possible route through the roundabout constitutes one Frenet system. A route can for example be ``Enter the roundabout through the eastern entry and leave at the third exit''. Our example roundabout in Figure \ref{fig:traffic_sit} has $4\times4 + 1=17$ routes: four entries, four exits, and one bypass. By projecting the vehicle's physical states from a cartesian, world-fixed coordinate system onto the frenet-system of their route, the relations between the vehicles can be determined.

\subsection{Observation Space}
Each agent observes a local view of the environment. The observation vector, listed in \tabref{features}, is a set of features describing the state of the environment from the agent's point of view. The features are measured with respect to the center-of-mass of the vehicles. 
\begin{table}
        \centering
        \caption{Components of the observation vector}
        \label{tab:features}
        \scalebox{1.0}{
        \begin{tabular}{ l l l}
                \toprule
		\textbf{Feature} & \textbf{Symbol} & \textbf{Unit}\\
		\midrule
		Velocity & $v_\mathrm{ego}$ & \si{\metre\per\second}\\
		Distance to left boundary & $d_l$ & \si{\metre}\\
		Distance to right boundary & $d_r$ & \si{\metre} \\
		Heading relative to lane & $\varphi_0$ & rad. \\
		Heading rel. to lane in \SI{5}{\metre} & $\varphi_5$ & rad. \\
		Heading rel. to lane in \SI{10}{\metre} & $\varphi_{10}$ & rad. \\
		Heading rel. to lane in \SI{20}{\metre} & $\varphi_{20}$ & rad. \\
		Current road curvature & $\kappa$ & $\si{\metre}^{-1}$\\[4pt]
		Inverse TTC to preceding vehicle & $\mathrm{TTC}^{-1}$ & \si{\second^{-1}} \\
		Distance to preceding vehicle & $d_\text{ego,pv}$ & \si{\metre} \\[4pt]

		Distance to next yield line & $d_\text{ego,yield}$ & \si{\metre} \\
		Conflicting vehicle's velocity & $v_\text{confl.}$ & \si{\metre\per\second} \\
		Distance of confl. veh. to conflict zone & $d_\text{confl.,yield}$ & \si{\metre} \\
                \bottomrule
        \end{tabular}
        }
\end{table}

The features can be divided into features describing the state of the ego vehicle, its relation to the preceding vehicle and its relation to the conflicting vehicle. A preceding vehicle is the next vehicle in front of the ego vehicle driving on the same road segment as the ego vehicle. The conflicting vehicle is the closest vehicle on a different lane that the ego vehicle has to give way to. In our example, this is always the closest inner-roundabout vehicle, as long as the ego vehicle has not entered the roundabout. If no preceding or conflicting vehicle exists, the values are set to reasonable defaults.

For brevity, we only explain the non-intuitive features. Some features, such as the heading $\phi_{\{0, 5, 10, 20\}}$ relative to the lane in 0--20\,\si{\meter} are dependent on the route that the agent is planning to take. Each agent is randomly assigned a fixed route that does not change during the simulation. The features describing the relation between the ego vehicle and its preceding vehicle are: $d_\mathrm{ego, pv}$ and $\mathrm{TTC}^{-1}$. The distance measure $d_\mathrm{ego, pv}$ describes the bumper-to-bumper distance of the ego vehicle to its preceding vehicle measured along the center of the carriageway. The time to collision ($\mathrm{TTC}$) is the time it would take to crash into the preceding vehicle, when both keep  driving with constant velocity. We use the inverse ($\mathrm{TTC}^{-1}$), which clearly expresses the criticality of a car-following situation: A large positive value of $\mathrm{TTC}^{-1}$ indicates that strong braking is required, whereas a low or negative value suggests that it is safe to accelerate.

The features describing the relation between the ego vehicle and the closest conflicting vehicle are $d_\mathrm{ego, yield}, d_\mathrm{confl., yield}$, and $ v_\mathrm{confl.}$. The distance measures $d_\mathrm{ego, yield}$ and $d_\mathrm{confl., yield}$ describe the distance of the respective vehicle to the closest yield line to the ego vehicle. The velocity $v_\mathrm{confl.}$ describes the current velocity of the conflicting vehicle. This results in a total of $13$ features summarizing the local observation of one agent. 

\subsection{Action Space}
Each agent controls both its longitudinal and lateral motions by setting two continuous actions: the steering angle $\psi_\mathrm{steer}$, limited to the interval $[\ang{-45}, \ang{45}]$, and the acceleration $a_\mathrm{ego}$, limited to the interval $[\SI{-9}{\meter\per\second^2}, \SI{9}{\meter\per\second^2}]$. The vehicles cannot drive backwards. Thus, negative accelerations have no effect when $v_\mathrm{ego} =0$.

\subsection{Reward Function}
The reward function determines which states are desirable and which are not. For example, the agents are encouraged to achieve a certain velocity while not accelerating too strongly and avoiding collisions.

We use a linear reward function
\begin{equation}
    r = \bm{\omega}^\top \bm{\Phi},
\end{equation}
where the weight vector $\bm{\omega}$ determines the relative importance of each component of the feature vector $\bm{\Phi} = [\Phi_v, \Phi_{a_\text{lon.}}, \Phi_{a_\text{lat.}}, \Phi_{d_\text{lat.}}, \Phi_\text{dtpv}]^\top$. The components are described in the following.

Each feature is normalized by first clipping it to a reasonable range using the clipping function
\begin{align}
    \mathrm{clip}(x;\ x_{\min}, x_{\max} ) = \begin{cases}
        x_{\min} & \text{if} \quad x \leq x_{\min}, \\ 
        x & \text{if} \quad x_{\min} < x < x_{\max}, \\ 
        x_{\max} & \text{if} \quad x \geq x_{\max}. \\ 
    \end{cases}
\end{align}
In a second step, the features are scaled to the range $[0, 1]$. The features can be categorized into interactive and non-interactive features.

\emph{Non-interactive features}: 
To represent a driver's motivation to move forward, we define a velocity feature as
\begin{equation}
    \Phi_v = \frac{\mathrm{clip}(v_\mathrm{ego};\ 0, 12)}{12},
\end{equation} 
where $v_\mathrm{ego}$ is the velocity of the ego vehicle in $\si{\meter\per\second}$. The feature increases linearly until the ego vehicle has reached a velocity of \SI{12}{\meter\per\second}. In order to prevent the vehicle from exceeding the speed limit, no additional reward can be gained from driving faster than \SI{12}{\meter\per\second}.

High vehicle accelerations decrease the driver's comfort. Therefore, we include a feature for both the longitudinal $a_\mathrm{lon.}$ and the lateral $a_\mathrm{lat.}$ acceleration:
\begin{equation}
    \Phi_{a_\mathrm{lon.}} = \frac{\mathrm{clip}(a_\mathrm{lon.}^2;\ 0, 9^2)}{9^2},
\end{equation}
\begin{equation}
    \Phi_{a_\mathrm{lat.}} = \frac{\mathrm{clip}(a_\mathrm{lat.}^2;\ 0, 9^2)}{9^2}.
\end{equation}
Both accelerations are limited to an absolute value of $9 \frac{m}{s^2}$, which is close to the physically possible limits.

Driving closer to the road boundaries bears a higher risk of leaving the road in case of an unexpected event. Therefore, a feature for the lateral offset in meters of the vehicle is included:
\begin{equation}
    \Phi_{d_\mathrm{lat.}} = \frac{\mathrm{clip}(d_\mathrm{lat.}^2;\ 0, 10)}{10}.
\end{equation}

\begin{figure*}[!t]
      \centering
      \includegraphics[width=1\textwidth]{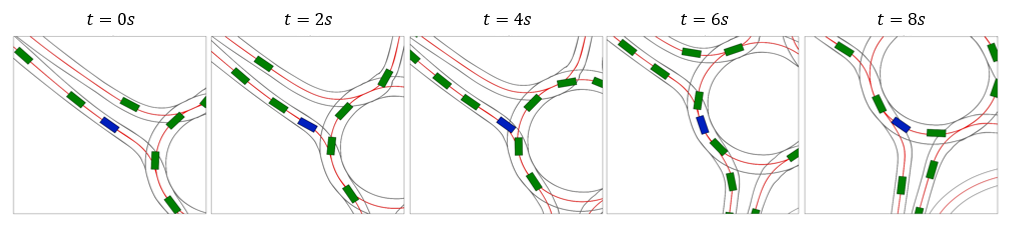}
      \caption{Temporal snapshots of one test episode, showing the agent (blue) waiting for a gap big enough to merge into the roundabout. All agents use a copy of the same shared policy.}
      \label{fig:temporalsnapshots}
\end{figure*}

\emph{Interactive features}:
To prevent the ego vehicle from tailgating its preceding vehicle, the distance to the preceding vehicle is included as a feature:
\begin{equation}\label{eq:reward-tailgate}
    \Phi_\mathrm{dtpv} = \frac{\mathrm{clip}((40-d_\mathrm{ego,pv})^2;\ 0, 40^2)}{40^2}.
\end{equation}

When the vehicle causes a collision with another vehicle or leaves the road, the current episode terminates and a constant reward of $r=-1$ is returned. Thus, collisions are strongly discouraged.

Determining a weight vector $\bm{\omega}$ that trades off between the components of $\bm{\Phi}$ and leads to realistic, human-like behavior is a hard task. We use the projected apprenticeship learning method proposed by Abbeel \etal \cite{Abbeel04} to reconstruct the weights from a set of real-world trajectory recordings. The method adapts the weights until the trajectories generated by the policy resemble the ground truth trajectories.  
The weights obtained through this method are 
\begin{align}
    \bm{\omega} = [0.38, -0.71, -0.21, -0.16,
                     -1.98\times10^{-2}]^\top.
\end{align}

Based on the sign of each weight, we can interpret the reward function: The goal is to maximize the velocity, while having low longitudinal and lateral accelerations and staying close to the road center. The distance to the preceding vehicle has a relatively low influence. 

\section{EXPERIMENTS}
Training is performed by executing the model in randomly initialized traffic situations. The vehicles in the traffic situation share the same policy, but their input representation is the observation of the environment from their point of view. 

\subsection{Initialization}
When initializing a new traffic situation, several vehicles are sampled in the map, as shown in Figure \ref{fig:traffic_sit}. Each vehicle is added at a random position on the road under the constraint that a distance of at least \SI{5}{\meter} between two successive vehicles and a distance of at least \SI{60}{\meter} to the end of the road is ensured. The initial velocities of the vehicles are sampled from a uniform distribution bounded to $[\SI{5}{\meter\per\second}, \SI{12}{\meter\per\second}]$. Each vehicle is given the objective to follow a randomly assigned route. To increase the diversity of the traffic situations, every time a new traffic situation is initialized, the number of vehicles added to the new traffic situation is randomly selected from $n_\mathrm{vehicles} \in \{15, 17, 19, 21, 23\}$.

\subsection{Training}
During training, $10^6$ time steps of duration $\Delta t = 0.2s$ are simulated. At one time step, each vehicle observes its local environment and samples an action according to the current policy. By executing the actions in the environment, every vehicle generates an experience sample, consisting of the original observation, the action, the next observation and the received reward for this transition. The experience samples of all vehicles are stored in a central experience replay buffer of size $10^5$. Every time step, a mini-batch of size $250$ is sampled from the experience replay buffer and used for training the networks. A new traffic situation is initialized when either one of several situations occurs: (i) at least one vehicle has reached the end of its road; (ii) a vehicle has caused a collision or has left the road; or (iii) after $25$ time steps. 

\subsection{Network Architectures} 
The \gls{sac} method trains two Q-networks and one policy network, which have the same architecture (up to the output dimensions). We used simple feedforward neural networks containing two hidden layers, which use the exponential linear unit as an activation function in the hidden layers, and the identity activation function at the output. The outputs of the policy network are used to parameterize one Gaussian distribution for each action. As proposed in \cite{Haarnoja18}, we bound the actions by applying a tanh function after sampling from the Gaussian distribution. The actions are scaled to their corresponding range during execution. The networks are trained with the Adam optimizer~\cite{Kingma14}. The learning rate for the Q-networks is set to $lr_\phi = 10^{-3}$ and for policy network to $lr_\theta = 10^{-4}$. The discount factor $\gamma = 0.99$ and for the soft target updates a $\rho=0.995$ is used. The parameter weighting the entropy term from \eqref{eq:objective-function} is set to $\alpha = 0.2$.

\subsection{Evaluation task}
The trained policy is evaluated in several traffic situations of different traffic densities. In each traffic situation, the controlled vehicle is initialized on a randomly selected road \SI{10}{\meter} in front of the roundabouts yield line. Additionally, a varying number of other vehicles are initialized randomly as described above. All vehicles in the traffic situation use a copy of the same policy to map their local observations to actions. The objective of each vehicle is to follow the road the vehicle is initialized on until the end of the road is reached. Each rollout of a traffic situation has four possible outcomes: success, caused collision, left the road, time-out. A rollout is successful when the ego vehicle has reached the end of its assigned route. This success criterion implies that the vehicle safely enters and leaves the roundabout without causing a collision with another vehicle or leaving the road. A time-out is declared, when the vehicle has not reached its goal within $150$ time steps. Note, the policy was only trained with $25$ time steps. All tests were performed for different traffic densities. To do so, we initialized $1000$ traffic situations for each number of vehicles in $n_\mathrm{vehicles} \in \{15, 17, 19, 21, 23\}$.

\subsection{Qualitative Results}
The model learns an efficient behavior policy to maneuver through the roundabout. Its behavior includes defensive yielding and interpreting the other traffic participants' intentions. Figure \ref{fig:temporalsnapshots} shows temporal snapshots of a test episode. The ego vehicle stops at the yield line and waits for a large enough gap to merge into the roundabout traffic. This is achieved without explicit communication between the ego vehicle and the vehicles already driving in the roundabout. Such communication would, for instance, be the usage of turn signals or the interpretation of the other human driver's reaction. Furthermore, when following another vehicle, the ego vehicle does not tailgate its preceding vehicle due to the reward defined in \eqref{eq:reward-tailgate}. 

\subsection{Generalization to Noise in the Environment}
\gls{rl} policies are well known for their tendency to overfit to their training environment. In case of our multi-agent environment, the learned policy is prone to overfit to the specific behavior of the other vehicles, as well as the specific road geometry used during training. For example, if the ego vehicle had learned that vehicles with right of way drive with constant velocity, it could exploit this information by entering the roundabout shortly before a vehicle with right of way, so that a collision almost occurs. However, when the vehicle driving in the roundabout violates this assumption, such behavior could lead to a collision. To evaluate whether the trained policy has overfit to the behavior of the other vehicles, we add random noise of different scales to the selected accelerations of the other vehicles. The noise is sampled from a zero-mean Gaussian distribution, where the standard deviation is varied. As we want to evaluate the performance of the ego vehicle, no noise is added to its acceleration. 

\begin{figure}[t]
      \centering
      \includegraphics[width=\columnwidth]{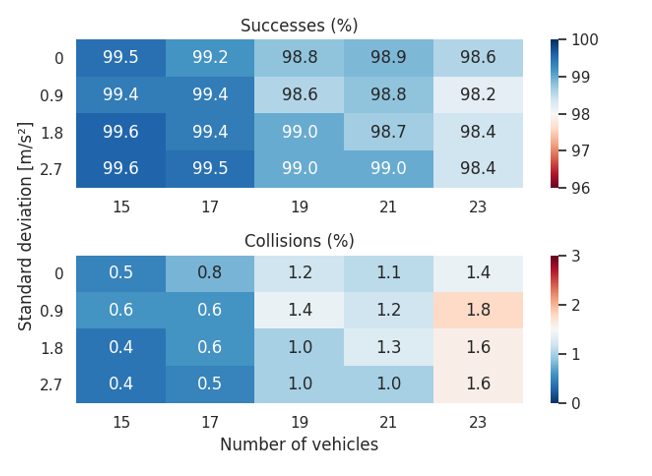}
      \caption{Success rate of the SAC policy driving through the training roundabout with a varying number of other agents. The other agents are controlled by the same policy, but their acceleration is perturbed with different levels of noise. While the simulated vehicle always stays on track and no time-outs occur, we observe significantly more collisions at higher traffic densities. However, for the different levels of noise, no significant change in the number of collisions can be observed.}
      \label{fig:urban}
\end{figure}

The performance of the trained policy is depicted in Figure \ref{fig:urban}, where each cell is the result of $1000$ simulations. The horizontal axis depicts the number of vehicles in the current traffic situation and the vertical axis depicts the standard deviation of the added random noise. Since in no traffic situation a time-out occurred and no traffic situation terminated because of a vehicle leaving the road, these statistics are not shown in the plot. The matrix plot shows that the learned policy generally performs better for less dense traffic situations. Furthermore, it can be seen that the vehicles success rate does not decrease significantly as a result of small random noise added to the accelerations of the other vehicles. This suggests that the learned policy is robust against  deviations from the expected behaviour of other vehicles. 

Note that the observed collision rate is still higher than in the real world. This indicates that in a few situations the learned driver model does not behave exactly as a human driver would. To tackle this issue, we trained a second model with a higher negative reward on collisions, which lead to all vehicles stopping within a few simulation steps. Thus, to obtain a driver model driving reasonably in most situations the negative reward on collisions must not be set too high. Nevertheless, the success rate is significantly higher than comparable works, see \cite{Chen19}.

\begin{figure}[t]
      \centering
      \includegraphics[width=\columnwidth]{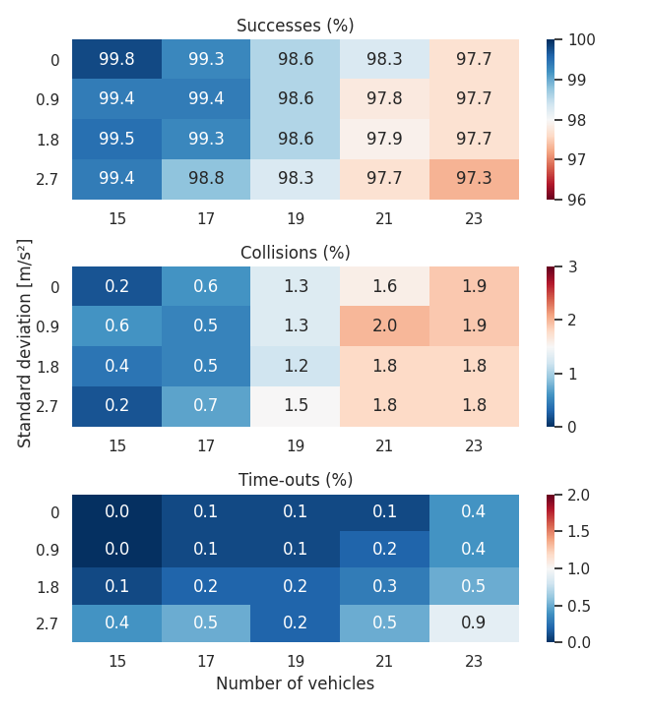}
      \caption{Performance of the SAC trained policy on an untrained roundabout. Compared to the known roundabout in Figure \ref{fig:urban}, we observe slightly more collisions at high traffic densities.}
      \label{fig:rural}
\end{figure}

\subsection{Generalization to Road Geometry}
In this paper, we train the policy only on one exemplary roundabout. To evaluate how the trained policy generalizes to changes in the environment, the same evaluation is performed on a second roundabout that the model has never seen during training.

The performance of the trained policy is depicted in Figure \ref{fig:rural}, where each cell is the result of $1000$ simulations. As in the evaluation above, the controlled vehicle always stays on track. However, time-outs occurred, thus, they are depicted in the figure as well. The obtained results are similar to the previous results in the training roundabout with respect to the traffic density and additional noise. The success rate of the learned policy is slightly decreased because of a small increase of the ego vehicle's collision rate and some timeouts. 

\section{CONCLUSION}
This work addresses the task of modeling the joint behavior of multiple vehicles in a roundabout, without allowing for explicit communication. The task is formulated in a \gls{marl} setting. We solve it using \gls{sac} and parameter sharing, assuming that every vehicle acts according to the same policy. This enables us to train the model without any prior assumptions on driver behavior and reduces the non-stationarity of the environment from one agent's point of view. Training is performed in a centralized manner by aggregating the experiences collected by all agents. We show that local observations of the environment suffice as an input to the policy network to learn good driving behavior. We empirically demonstrate the benefit of this approach to learn a policy generalizing well to unexpected behaviors of the other agents and to different road geometries.

For more realistic modeling of driver behavior, future work can investigate more sophisticated formulations of the reward function. We believe that this might further reduce the crash rate. Moreover, a systematic extension of the inverse reinforcement learning approach and comparison to real-world trajectories would be interesting.

For the policy, we use a simple feedforward neural network to map the current observation of one agent to its actions. Thus, in future work, one could investigate different network architectures such as a recurrent neural network to account for the past evolution of the traffic situation. We assume that including the past observations as input for the policy network could improve the agent's ability to reason about the other traffic participants' intentions. 

\addtolength{\textheight}{-7.0cm}

\bibliographystyle{IEEEtran} 
\bibliography{library.bib}


\end{document}